\documentclass[10pt,letterpaper,twocolumn]{article}
\usepackage[T1]{fontenc}
\usepackage{times}
\usepackage{amsmath,amssymb}
\usepackage{microtype}
\usepackage{graphicx}
\usepackage{booktabs,multirow,array,tabularx}
\usepackage{caption,subcaption}
\usepackage{enumitem}
\usepackage[authoryear,round]{natbib}
\usepackage{xcolor}
\usepackage{hyperref}

\setlist[itemize]{leftmargin=1.35em,itemsep=3pt,topsep=4pt,parsep=0pt}
\setlist[enumerate]{leftmargin=1.55em,itemsep=3pt,topsep=4pt,parsep=0pt}
\setcitestyle{aysep={,},citesep={;}}
\definecolor{ink}{RGB}{24,45,68}
\definecolor{linkblue}{RGB}{28,74,116}
\makeatletter
\renewcommand\section{\@startsection{section}{1}{0pt}%
  {-13pt plus -2pt minus -2pt}{5pt plus 1pt}%
  {\normalfont\fontsize{13}{15}\selectfont\bfseries\color{ink}}}
\renewcommand\subsection{\@startsection{subsection}{2}{0pt}%
  {-10pt plus -2pt minus -1pt}{4pt plus 1pt}%
  {\normalfont\fontsize{11}{13}\selectfont\bfseries\color{ink}}}
\renewcommand\paragraph{\@startsection{paragraph}{4}{0pt}%
  {-7pt plus -2pt minus -1pt}{-0.55em}{\normalfont\normalsize\bfseries}}
\makeatother

\newcommand{\enginename}{\textsc{SERG}}
\newcommand{\orgworld}{\textsc{OrgWorld}}
\newcommand{\owadops}{\textsc{OrgWorld-AdOps}}
\newcommand{\owledger}{\textsc{OrgWorld-Ledger}}
\newcommand{\PaperTitle}{Same Procedure, Different Rules: Continuous Error-Driven Adaptation Across Contexts}
\newcommand*{\AuthorNames}{Haozheng Du\textsuperscript{1}, Emily Lu\textsuperscript{1}, Hangfeng He\textsuperscript{2}}
\newcommand*{\AuthorAffiliations}{\textsuperscript{1}Enmesh AI\qquad \textsuperscript{2}University of Rochester}
\newcommand*{\AuthorContact}{bill@enmesh.ai, emily@enmesh.ai, hangfeng.he@rochester.edu}

\hypersetup{
  pdftitle={\PaperTitle},
  pdfauthor={\AuthorNames},
  pdfsubject={Research preprint},
  pdfkeywords={LLM agents, continual learning, knowledge graphs, policy compliance, enterprise workflows},
  colorlinks=true,linkcolor=linkblue,citecolor=linkblue,urlcolor=linkblue,
  pdfdisplaydoctitle=true
}

\renewenvironment{abstract}{%
  \centerline{\large\bfseries Abstract}%
  \setlength{\leftmargini}{2em}%
  \vspace{-0.12in}\begin{quote}%
}{\par\end{quote}\vskip 0.12in}

\begin{document}
\twocolumn[{%
\begin{minipage}{\textwidth}
\centering
{\color{ink}\bfseries\fontsize{19}{22}\selectfont
Same Procedure, Different Rules:\\
Continuous Error-Driven Adaptation Across Contexts\par}
\medskip
\ifx\AuthorNames\empty
  \typeout{Enter all author names in authors.tex before submission.}
\else
  {\normalsize\bfseries\AuthorNames\par}
  \ifx\AuthorAffiliations\empty\else\smallskip{\normalsize\AuthorAffiliations\par}\fi
  \ifx\AuthorContact\empty\else\smallskip{\normalsize\AuthorContact\par}\fi
\fi
\medskip
{\color{ink}\rule{\linewidth}{0.7pt}\par}
\medskip
\end{minipage}
}]

\begin{abstract}
Agents deployed across organizations face a structured stability--plasticity problem. They must reuse common procedures while keeping policy exceptions local, since a repair that works in one organization can violate the rules of another. We introduce the \textbf{Scoped Error Repair Graph (\enginename)}, a correction layer that uses two knowledge graphs to adapt an agent without updating its model weights. A workflow graph represents executable steps, transitions, and policy rules. An error--fix graph records typed failures, validated repairs, and their contexts so the agent can assess whether a repair applies to a new task. We also introduce \orgworld{}, two enterprise benchmarks (\owadops{} and \owledger{}) in which synthetic organizations execute common workflows under distinct policies. On both \orgworld{} benchmarks, \enginename{} outperforms the stronger of the plain and few-shot baselines by 4.2--15.0 percentage points across three LLM backbones. When local rules override standard procedures on \owledger{}, \enginename{} improves compliance over few-shot prompting. \enginename{} also generalizes well to external benchmarks, improving task success on AppWorld Test-Challenge and full-task pass rates on SpreadsheetBench~2. As correction experience accumulates, \enginename{} improves held-out performance across both \orgworld{} benchmarks without updating model weights, providing evidence of continual learning.
\end{abstract}

\section{Introduction}

Large language model agents are increasingly deployed to execute the same workflow across many contexts, such as client brands, code repositories, or business units. Within each context, much of the operational work consists of a small set of workflows executed repeatedly: a support team resolves the same categories of tickets every day, and a finance team issues invoices and applies payments every billing cycle. The workflow is largely standard across contexts, but its rules vary and change over time: one client authorizes refunds under \$50 without escalation, while another requires manager approval for any refund. Such rules are often tacit and discovered only when violated \citep{polanyi1966tacit}.

An agent must therefore retain procedure that holds everywhere while learning rules that hold only locally. Because each workflow recurs, a correction learned once can be reused many times within its context, and a correction applied in the wrong context can cause the same error many times. This is an instance of the stability--plasticity dilemma \citep{grossberg1982,mermillod2013stability} in which the boundary between stable and plastic knowledge is not observed. We call the set of contexts in which a rule holds its \emph{scope}. A rule encountered in one context carries no indication of whether its scope is global or local, and a mis-scoped rule typically surfaces only when misapplied elsewhere, often in output that is fluent and procedurally valid.

Our work builds most directly on agents that accumulate experience across episodes as reflections, insights, or reusable workflows \citep{shinn2023reflexion,zhao2024expel,wang2025awm,ouyang2026reasoningbank}, which show that agents can adapt substantially without retraining. We extend this line of work to organizations that share a workflow under conflicting rules, by recording the context in which each lesson was learned and using it as evidence for the lesson's scope; Section~\ref{sec:related} discusses further connections.

We introduce \textbf{Scoped Error Repair Graph (\enginename)}, a training-free correction layer that pairs a workflow representation (candidate steps, constraints, and verification structure) with an evolving error--fix store of typed failures and validated repairs, each attributed to its context. Validation across multiple contexts provides evidence of shared procedure. SERG retains the contexts in which repairs were validated and assesses their applicability to the current task before reuse.

Evaluating this capability requires knowing the true scope of each rule. Existing agent benchmarks have advanced evaluation across many tasks and domains, typically with a single policy per domain (e.g., the retail and airline domains of $\tau$-bench). They are designed primarily to measure breadth across tasks, and less often capture a single workflow executed repeatedly by organizations with different rules. We complement them with \orgworld{}, comprising \owadops{} (20 advertisers) and \owledger{} (10 companies), in which synthetic organizations execute shared workflows under different policies, and each rule's scope is known to the evaluator but hidden from the agent. Both benchmarks include held-out organizations and conflict cases, in which a local rule overrides standard practice.

We evaluate \enginename{} with three LLM backbones (Gemma~4 26B A4B, GPT-5.6 Luna, and Claude Sonnet~5). \enginename{} outperforms plain and few-shot agents with every backbone, improving over the stronger baseline by 4.2--11.7 percentage points on \owledger{} and 5.7--15.0 points on \owadops{}. On the 23 \owledger{} conflict instances, \enginename{} raises compliance from 0 to 12 instances with Luna and from 2 to 17 with Sonnet relative to the few-shot baseline. Additional development experience improves five of six \orgworld{} scores (one tie), and removing repair abstraction lowers performance on all four benchmarks. With both evaluated backbones, \enginename{} also improves AppWorld \citep{trivedi2024appworld} Test-Challenge success by 12.5--23.8 points over few-shot agents and SpreadsheetBench~2 \citep{zhu2026spreadsheetbench2} full-task pass rate by 5.0 points.

In summary, our contributions are as follows. (1)~We define \emph{scoped procedural learning}, in which an agent must learn from its own failures both a correction and the set of contexts in which it applies. (2)~We propose \enginename{}, a training-free correction layer that retains the context of each validated repair and assesses its applicability before reuse. (3)~We introduce \orgworld{}, two enterprise workflow benchmarks in which the scope of every rule is known by construction. (4)~We show that \enginename{} improves three backbones on \orgworld{} and two backbones on AppWorld and SpreadsheetBench~2, and that additional development experience improves five of the six \orgworld{} scores (\S\ref{sec:experiments}).

\section{Related Work}
\label{sec:related}

\paragraph{Shared and context-specific knowledge in model parameters.}
Continual learning retains earlier knowledge by regularizing the parameters on which it depends~\citep{kirkpatrick2017overcoming}, task-free variants relax the assumption that task boundaries are given~\citep{aljundi2019taskfree}, and context-specific behavior can be served through separate low-rank adapters~\citep{hu2022lora,sheng2024slora} or targeted edits to factual associations~\citep{meng2022rome,meng2023memit}. The model editing literature has developed the notion of scope most explicitly: GRACE applies each stored edit only within a neighborhood of the edited input~\citep{hartvigsen2023grace}, and SERAC uses a learned scope classifier to decide whether a stored edit applies to a new input~\citep{mitchell2022serac}. We adopt this notion of scope and carry it from factual edits to procedural rules in agent workflows, adding a complementary source of evidence: the set of contexts in which a correction has been validated. Multi-task learning~\citep{caruana1997multitask,liu2017adversarial} and personalization~\citep{salemi2024lamp} similarly separate shared from specific knowledge, with the partition typically given by the architecture or by user identity; in our setting, the applicability of a correction is assessed using the current context and accumulated experience.

\paragraph{Policies supplied in context.}
Guardrail systems and policy-conditioned agents enforce specified rules at execution time~\citep{xiang2025guardagent,wang2026agentspec}, establishing policy adherence as a core requirement for deployed agents. We extend this setting to policies that vary across contexts sharing a workflow, where a local rule may be incompletely documented and may override standard practice in one organization but not another. Our focus is on assessing the applicability of experience in addition to reading these rules from documents.

\paragraph{Experience-accumulating agents.}
The work closest to ours improves agents across episodes without retraining by accumulating experience in an external memory, in the form of verbal reflections~\citep{shinn2023reflexion}, insights extracted from successes and failures~\citep{zhao2024expel}, reusable skills and workflows~\citep{wang2024voyager,wang2025awm}, induced rules and manuals~\citep{zhu2023htt,chen2024automanual}, evolving playbooks and strategy memories~\citep{suzgun2026dynamic,zhang2026ace,ouyang2026reasoningbank}, and managed long-term memory~\citep{packer2023memgpt}. Together, these works show that agents can improve substantially from their own deployment experience. They typically organize memory by task or environment and retrieve entries by relevance to the current task, which provides an implicit form of scoping. \enginename{} builds on this design by recording each failure and validated repair together with the context in which it occurred, so that corrections validated across contexts can be distinguished from those validated in only one. This contextual attribution is complementary to these memory designs: it preserves evidence about where a lesson has worked, regardless of the form in which that lesson is stored.

\paragraph{Verification and recovery during execution.}
LLMs can critique and revise their own outputs~\citep{madaan2023selfrefine,shinn2023reflexion}, and \citet{huang2024cannot} find that such self-correction is most reliable when it draws on external feedback. Grounding critique in tool or execution feedback improves reliability~\citep{gou2024critic,chen2024selfdebug}, as do step-level verifiers~\citep{lightman2024verify} and LLM judges~\citep{zheng2023judging}. Analyses of policy-constrained agents show that many failures are silent~\citep{reddy2026reasonless,cao2026beyond}, and failure taxonomies provide a vocabulary for diagnosing them~\citep{cemri2025mast}. Our verification component draws on these findings, combining mechanical checks with an evidence-grounded judge without requiring reference answers, and retains validated repairs so that a fix verified in one episode can be reused in later episodes when the current evidence supports reuse.

\paragraph{Agent benchmarks.}
Agent benchmarks span multi-application API tasks~\citep{trivedi2024appworld}, enterprise software environments~\citep{drouin2024workarena,boisvert2024workarenapp,huang2025crmarenapro}, a simulated software company~\citep{xu2024theagentcompany}, compliance with written policies in multi-step interactions~\citep{yao2024taubench,barres2025tau2,levy2026stwebagentbench}, and spreadsheet manipulation~\citep{ma2024spreadsheetbench}. Enterprise benchmarks in particular have brought agent evaluation close to realistic workplace settings. \orgworld{} adds a complementary axis of variation: it holds the workflow fixed and varies the organization executing it.

\section{Dataset Construction}
\label{sec:dataset}
Real enterprise workflows are often difficult to access for research, and synthetic environments have made controlled, reproducible agent evaluation possible~\citep{yao2024taubench,trivedi2024appworld}. We build on this approach with \orgworld{}, two enterprise workflow benchmarks constructed using a shared recipe in accounting (\owledger{}) and advertising operations (\owadops{}).

In both domains, the rules that determine the correct output are rarely written down as a specification; they live in past invoices and reports, templates, procedure documents, memos, and the quirks of the data itself. We therefore do not give agents a rule book. A discount policy may be visible only in how past invoices were structured, and a client's billing cap only in a note on its insertion order.

\subsection{Why Synthetic Organizations}
\label{sec:why-synthetic}
To evaluate adaptation across organizations, we need to distinguish general conventions from local policies. Real organizational records show what was done, but not whether it was done because of a general convention or a local policy, and local policies are often undocumented or proprietary. Synthetic organizations let us declare each rule's scope before generating any data.
Synthetic benchmarks also raise reasonable questions about realism~\citep{liu2024bestpractices}, label correctness~\citep{zhu2025abc}, diversity~\citep{long2024llmsynthetic}, and bias toward the generating model family~\citep{xu2026selfbias,panickssery2024selfpref}; see also~\citet{reuel2024betterbench}. We designed the construction around these questions and report the corresponding evidence in Section~\ref{sec:validity}.

\subsection{Dataset Overview}
\label{sec:dataset-overview}
\paragraph{\owledger{}.}
The benchmark contains 500 task instances across 10 synthetic companies, covering five accounting workflows: invoicing, payment linking, sales tax, multi-currency transactions, and financial reporting. Each workflow contains ten scenarios instantiated across all ten companies. The organizational knowledge corpus comprises 359 documents (approximately 217K words) encoding 313 policy signals. Given a natural-language request, structured inputs, and company documents, the agent must perform the required operations through the QuickBooks Online API according to the company's policies. Correctness is checked at three levels: workflow invariants, scenario invariants, and company-specific acceptable variants.

\paragraph{\owadops{}.}
The benchmark contains 20 advertising campaigns from 20 synthetic advertisers, with 18,540 scored output cells. Each campaign defines one task instance. The agent receives raw delivery exports, an order-management record, an insertion order, and an empty report template. It must reconcile records across sources, calculate delivery metrics and charges, and complete the report according to the advertiser's billing and reporting rules. Reports are scored cell by cell within a 0.1\% relative tolerance.

\paragraph{Data splits.}
Our experiments use 30 training, 30 development, and 120 test instances from \owledger{}, covering two, two, and six companies, respectively (180 of the 500 generated instances). For \owadops{}, we use five training, five development, and ten test campaigns, with 14,741 scored cells in the test set. Organizations are disjoint across the three splits in both benchmarks. In \owledger{}, scenarios are also disjoint, while all five workflow families appear in each split (Appendix~\ref{app:exp-setup}).

\begin{figure}[!htbp]
\centering
\includegraphics[width=\columnwidth]{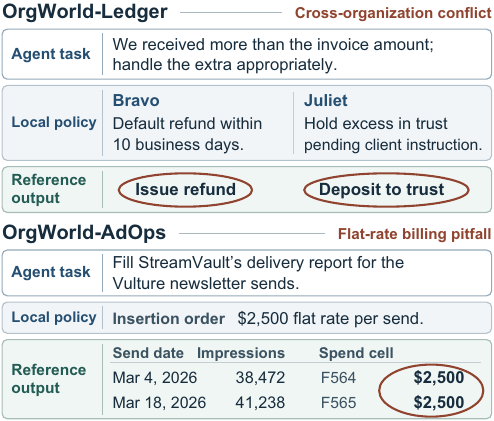}
\caption{\textbf{How local rules determine the reference output.} Ovals mark the conflicting Ledger actions and the identical AdOps charges despite different impression counts. Input materials and reference answers derive from the same organization or campaign specification.}
\label{fig:orgworld-examples}
\end{figure}

\paragraph{Policy variation.}
In \owledger{}, 23 of the 120 test instances contain a local policy that overrides the documented workflow default. In \owadops{}, advertiser-specific rules change the expected output in nine of the ten test campaigns, affecting 9.9\% of the scored cells (median 9\% per campaign). Figure~\ref{fig:orgworld-examples} illustrates how local rules determine correct actions or outputs. These properties make \orgworld{} suitable for studying policy compliance, procedural knowledge transfer, and agent adaptation across organizations. Appendices~\ref{sec:ledger} and~\ref{sec:adops} provide further examples.

\subsection{Construction}
\label{sec:pipeline}
\paragraph{Real structure, synthetic content.}
File schemas, report templates, API contracts, procedure documents, and document genres come from real enterprise artifacts; names and values are synthetic. \owadops{} is based on a large digital publisher's report templates and training materials, with each platform's real export format, including its known quirks, documented in a schema specification. \owledger{} uses the QuickBooks Online API, and its companies are modeled on real customer case studies of accounting-platform usage.

\paragraph{One specification per organization.}
Following~\citet{yao2024taubench} and~\citet{trivedi2024appworld}, each organization is written as a structured specification from which every input artifact and ground-truth label is derived. We extend this construction by declaring, for each rule, whether it is standard practice or a local policy. These scope labels are available to the evaluator but not to the agent. Specifications are drafted by LLMs from these real sources and reviewed by the authors. In \owledger{}, policy signals are encoded at different levels of difficulty, ranging from explicit statements to omissions. GPT-5.2 and Claude Opus~4.6 realize the documents from these specifications without access to tasks or reference answers. For \owadops{}, seeded generators write each platform export, order record, and insertion order from the same campaign specification, with deliberate naming mismatches across systems.

\paragraph{Declared variability.}
Variability is designed along explicit dimensions at five levels, and organizations are chosen to cover them: the entity profile (e.g., industry, size from 1 to 150 staff, tax jurisdictions, advertising platform mix), decision behavior (e.g., escalation bias, which delivery source is billable), domain rules (e.g., accounting basis, tax treatment, cost methods, billing caps), the knowledge corpus (e.g., size, coverage gaps, staleness, report templates), and individual artifacts (e.g., author voice, noise, and how explicitly each policy is encoded). We check that every value of every dimension is used, that no two organizations are near-duplicates, and that each organization's files match their target mix of formats and noise.

\paragraph{Policy edge cases.}
Edge cases are planted in both artifacts and tasks, including rules that override standard practice and rules that appear in only one artifact. The same request may therefore have different correct outputs across organizations (Table~\ref{tab:qb-policies}). Deriving reference outputs from the same specifications as the inputs makes these policy differences explicit to the evaluator.

\subsection{Validity}
\label{sec:validity}
Inputs and labels are derived from the same specification; for \owadops{}, a traceability checker verifies the generated inputs against the expected report. \owadops{} inputs are produced by deterministic code; for \owledger{}, whose documents are realized by LLMs, we evaluate backbones from three model families and report results for each (Table~\ref{tab:main-results}).

\section{Approach}

\label{sec:approach}
\begin{figure*}[!t]
\centering
\includegraphics[width=\linewidth]{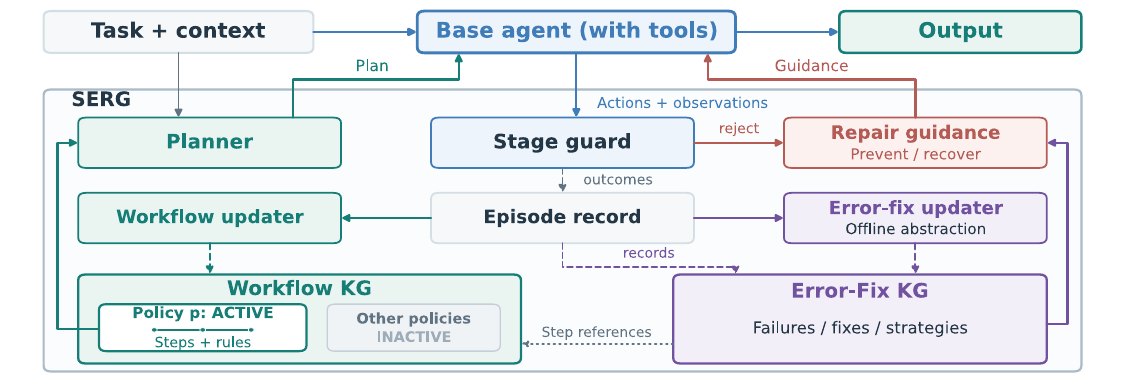}
\caption{\textbf{SERG architecture and dataflow.} Planning selects the policy-specific subgraph. The linked repair strategies guide prevention and recovery. Solid arrows show execution and graph reads. Dashed arrows record experience and update the KGs. The dotted arrow links error instances and repair summaries to the workflow steps they reference.}
\label{fig:engine-mechanism}
\end{figure*}

\enginename{} is a plug-and-play, context-aware correction layer for a base agent. It supplies a task-specific workflow, retrieves relevant correction experience, checks intermediate outcomes, and invokes recovery. Its persistent state comprises a Workflow Knowledge Graph and an Error--Fix Knowledge Graph. A stage guard mediates execution, while separate updaters improve repair knowledge and workflow structure. The base model remains fixed: adaptation changes external knowledge and the guidance supplied to subsequent executions. Figure~\ref{fig:engine-mechanism} summarizes the dataflow; Sections~\ref{sec:policy-planning}--\ref{sec:serg-updates} describe planning, verification, and graph updates.

\subsection{Two Complementary Knowledge Graphs}
\label{sec:policy-planning}
\begin{figure}[!htbp]
\centering
\includegraphics[width=\columnwidth]{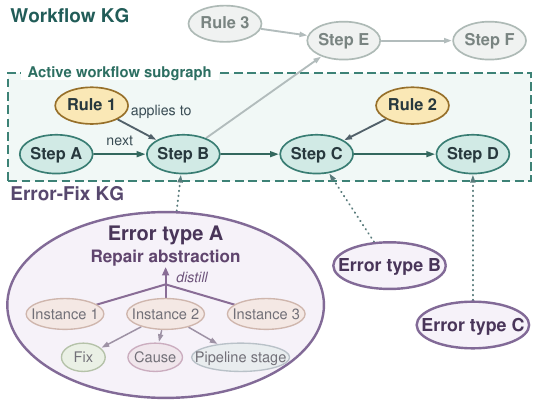}
\caption{\textbf{Structure of the two knowledge graphs.} In type A, the offline abstractor distills recurring causes and successful repairs across error instances into a repair abstraction stored on the type.}
\label{fig:kg-structure}
\end{figure}

The Workflow KG represents executable steps as nodes and transitions between them as edges, with policy rules linked to the steps they constrain (Figure~\ref{fig:kg-structure}). It is initialized from available documentation and task material. Step metadata describes arguments, outputs, and intent for planning and verification. When the planner first encounters a test organization, it can inspect the entire accumulated Workflow KG and all warm-up repair abstractions in the Error--Fix KG. The planner uses the task materials to select candidate nodes from the current Workflow KG. If a required step is missing, it proposes a new step node and the transitions that connect it to the plan. The selected steps, transitions, and applicable policy rules define the active workflow subgraph. Together with the linked repair abstractions, they form the \textbf{policy-specific subgraph} used for subsequent reads within that instance. Proposed steps and transitions remain local to the task until the workflow updater promotes them.

The Error--Fix KG starts empty. Each error-type node groups error instances. Each instance links directly to its fix, cause, and pipeline stage (Figure~\ref{fig:kg-structure}). Instances record context, actions, state, and repair outcomes, including failed attempts. Error types can be causally linked. Both instances and type-level summaries can reference workflow steps. At test time the agent retrieves warm-up summaries, while individual warm-up instances remain inaccessible.
For example, consider a tax calculation task in \owledger{}, where a company's policy requires separate analysis of hardware, software, and training sold as a \$5,000 bundle. Tax analysis and invoice code generation can be represented as workflow nodes connected by a transition edge. When the generated code discards the earlier analysis and creates a single non-taxable invoice line, the corresponding error instance can link to the code-generation stage, its cause (discarding the analysis), and its repair (creating three separate invoice lines from the earlier analysis). Figure~\ref{fig:trace-tax9} shows the execution trace.

\subsection{Stage Guard and Recovery}
The stage guard checks whether each stage's output supports advancing the workflow, covering explicit execution failures and silent errors. It combines mechanical checks against metadata and environment responses with an evidence-grounded LLM judgment; either can reject a step. Mutations require verified target selection. The guard uses agent-accessible evidence, not held-out reference answers. Acceptance is an operational decision, not a guarantee of final correctness. Failures are recorded, and recovery identifies a suspected source in the current implementation, an earlier step, or the plan. This triggers bounded regeneration, backtracking, or replanning.

For NovaBright Energy in \owadops{}, the guard flagged missing required fields and then empty extractions. After two revisions, the report covered all eleven routed items. For Kindred Pet Care, the guard checked a recalled one-entry-per-item rule by counting packets instead of the items they contained. It rejected a correct extraction, and the subsequent repair assigned an item to the wrong row (Appendix~\ref{sec:cases}).

\subsection{Two KG Updaters}\label{sec:serg-updates}
During warm-up, the \emph{error--fix updater} attaches a \emph{validated repair} to its failure record when SERG's execution-time checks pass and the benchmark grader confirms that every applicable cell or check in that execution is correct. The offline abstractor distills each type's linked records into a \emph{repair abstraction} summarizing recurring causes, the stages where errors occurred, and the actions that succeeded in context. It stores this summary on the error-type node. Before reusing it, an LLM judge checks whether the current evidence supports the same diagnosis and action. During testing, SERG relies on execution-time checks alone. The benchmark grader independently scores the delivered output after the run.

The \emph{workflow updater} retains executable structure supported by successful episodes. Bounded read-only probes can resolve missing information before action drafting. After an episode completes successfully under the execution checks and includes exploration, the updater can store a learned code step with its APIs and intent, add transitions from supporting reads, and link the learned step to a record of the exploration in the Error--Fix KG. Later tasks can reuse the steps and repair abstractions accumulated during warm-up with the backbone parameters held fixed.

\section{Experiments}
\label{sec:experiments}
We ask three questions. (\textbf{RQ1}) Does \enginename{} improve base agents on \orgworld{}? (\textbf{RQ2}) Do these gains extend to public benchmarks, including tasks on real business spreadsheets? (\textbf{RQ3}) Does extending warm-up from training alone to training followed by development improve scores on the same held-out test instances?

\begin{table*}[!t]
\centering
\caption{\textbf{Test performance and token usage across four benchmarks.}
Scores are percentages. \owadops{} cell accuracy is averaged equally across test campaigns. Within each backbone and benchmark, bold marks the highest score for each performance metric and the lowest test-token usage across configurations. All ties are bold. Dashes indicate configurations for which we could not complete evaluation within the backbone's context window. This affected all Gemma configurations on AppWorld and SpreadsheetBench~2, as well as the few-shot baselines for Luna and Sonnet on SpreadsheetBench~2.
SERG (ours) uses training and then development for warm-up. SERG (train-only) uses training alone. Test tokens exclude warm-up costs and are reported in millions for \orgworld{} and in thousands per test instance for SpreadsheetBench~2.}
\label{tab:main-results}
\label{tab:public-results}
\label{tab:appworld-results}
\label{tab:spreadsheet-results}
\small
\setlength{\tabcolsep}{1.65pt}
\renewcommand{\arraystretch}{1.06}
\begin{tabular*}{\textwidth}{@{\extracolsep{\fill}}ll*{9}{c}@{}}
\toprule
& & \multicolumn{2}{c}{\owadops{}} & \multicolumn{2}{c}{\owledger{}}
& \multicolumn{2}{c}{AppWorld} & \multicolumn{3}{c}{SpreadsheetBench~2} \\
\cmidrule(lr){3-4}\cmidrule(lr){5-6}\cmidrule(lr){7-8}\cmidrule(l){9-11}
Backbone & Configuration & Cell acc. & Tok. (M) & Success & Tok. (M) & Normal & Challenge & Full pass & \shortstack{Cell pass} & Tok. (K) \\
\midrule
\multirow{4}{*}{\shortstack[l]{Gemma 4\\26B A4B}} & Baseline & 23.4 & 4.58 & 12.5 & \textbf{2.29} & \multicolumn{2}{c}{\multirow{4}{*}{\textemdash}} & \multicolumn{3}{c}{\multirow{4}{*}{\textemdash}} \\
 & Baseline + Few-shot & 24.5 & 6.06 & 12.5 & 20.13 & \multicolumn{2}{c}{} & \multicolumn{3}{c}{} \\
 & SERG (train-only) & \textbf{39.5} & 5.09 & 20.8 & 4.85 & \multicolumn{2}{c}{} & \multicolumn{3}{c}{} \\
 & SERG (ours) & \textbf{39.5} & \textbf{4.04} & \textbf{24.2} & 4.91 & \multicolumn{2}{c}{} & \multicolumn{3}{c}{} \\
\midrule
\multirow{4}{*}{\shortstack[l]{GPT-5.6\\Luna}} & Baseline & 44.7 & \textbf{1.43} & 20.8 & \textbf{1.66} & 22.6 & 19.0 & 29.0 & 81.5 & \textbf{168} \\
 & Baseline + Few-shot & 44.1 & 2.52 & 29.2 & 17.5 & \textbf{63.7} & 29.8 &\multicolumn{3}{c}{\textemdash} \\
 & SERG (train-only) & 44.8 & 2.11 & 29.2 & 3.21 & \textbf{63.7} & 48.2 & 31.0 & \textbf{84.5} & 172 \\
 & SERG (ours) & \textbf{52.5} & 2.20 & \textbf{33.3} & 3.18 & \textbf{63.7} & \textbf{53.6} & \textbf{34.0} & 83.9 & 192 \\
\midrule
\multirow{4}{*}{\shortstack[l]{Claude\\Sonnet 5}} & Baseline & 71.3 & \textbf{6.21} & 17.5 & \textbf{2.67} & 61.9 & 45.2 & 32.0 & 82.2 & \textbf{536} \\
 & Baseline + Few-shot & 71.3 & 9.48 & 40.0 & 27.9 & 63.7 & 47.6 & \multicolumn{3}{c}{\textemdash} \\
 & SERG (train-only) & 69.0 & 6.54 & 43.3 & 4.75 & \textbf{66.1} & 57.7 & 34.0 & 82.9 & 589 \\
 & SERG (ours) & \textbf{77.0} & 6.25 & \textbf{49.2} & 5.25 & 65.5 & \textbf{60.1} & \textbf{37.0} & \textbf{85.7} & 591 \\
\bottomrule
\end{tabular*}
\end{table*}

\subsection{Experimental Setup}
\label{sec:setup}
\paragraph{Benchmarks, backbones, and agent frameworks.}
We evaluate \owadops{} and \owledger{} with \textbf{Gemma 4 26B A4B}, \textbf{GPT-5.6 Luna}, and \textbf{Claude Sonnet 5}. We also evaluate Luna and Sonnet on AppWorld~\citep{trivedi2024appworld} and on the original release of SpreadsheetBench~2. We use ReAct~\citep{yao2023react} as the base agent on \owadops{}, \owledger{}, and AppWorld, and SWE-agent~\citep{yang2024sweagent} on SpreadsheetBench~2. On AppWorld, Test-Challenge is the primary split and Test-Normal provides an easier comparison. Our SpreadsheetBench~2 evaluation covers 192 Financial Modeling and Template (template filling) instances. Our split contains 41 training, 51 development, and 100 held-out test instances, with 50 test instances from each category. We refer to its validation split as development.

\paragraph{Conditions and correction experience.}
Within each benchmark, all configurations use the same backbone and environment for a given comparison. The plain baseline on \orgworld{} receives the task inputs and full documentation. On \owadops{} and \owledger{}, we include all input--output pairs from the corresponding training split in each few-shot prompt to narrow the information gap between the baseline and \enginename{}. On AppWorld, the few-shot baseline uses the two demonstrations supplied by the benchmark.

By default, SERG populates its two knowledge graphs by executing instances from the training split and then continuing on the development split of the same benchmark. Comparisons with the baselines (RQ1 and RQ2) measure the benefit of the full correction layer, including its accumulated graph knowledge. RQ3 compares default SERG with \textbf{SERG (train-only)} on the same test instances to measure the effect of additional development experience with the correction mechanisms held fixed. Within each configuration, every held-out instance runs independently from the same starting snapshot with fixed backbone parameters. Graph changes made during one test instance do not carry over to the next.
The \orgworld{} warm-up splits are described in Section~\ref{sec:dataset-overview}. On AppWorld, training and additional development warm-up use 57 instances each. The corresponding SpreadsheetBench~2 splits contain 41 and 51 instances (Appendix~\ref{app:exp-setup}).

\paragraph{Metrics and costs.}
A \emph{task instance} is one benchmark input assigned to the agent. It can yield multiple executions during repair and multiple scored output cells. On \owadops{}, we compute the fraction of correct cells within each of the ten held-out campaigns, then take the unweighted mean of those ten accuracies. Five reports contain 279 scored cells in total. The other five require one row per placement per day and contain 14,462 cells in total. Averaging by campaign gives the two report formats equal weight. \owledger{} reports the fraction of 120 held-out company--scenario pairs solved, and AppWorld reports the same metric on 168 instances per test split. SpreadsheetBench~2 reports full-task pass rate as its primary metric and cell pass rate for partial correctness. We compute differences in task success from pass counts before rounding. Test-token counts sum input and output tokens, in millions across the test set for \orgworld{} and in thousands per test instance for SpreadsheetBench~2. Appendix~\ref{app:cost-details} gives the breakdown and the separate \orgworld{} warm-up costs.

\subsection{Results}
\label{sec:results}
\label{sec:continual-results}
\label{sec:generalization-results}
\label{sec:cost-results}
\label{sec:benefit-patterns}

\paragraph{Improvement over base agents (RQ1).}
SERG outperforms both the plain and few-shot baselines for all three backbones on both \orgworld{} benchmarks (Table~\ref{tab:main-results}). On each benchmark, SERG delivers its largest proportional gain over the few-shot baseline with Gemma, the backbone with the lowest baseline accuracy.

\paragraph{Generalization beyond \orgworld{} (RQ2).}
On AppWorld, SERG improves on the plain baseline on both test splits with both backbones (Table~\ref{tab:public-results}). Relative to the few-shot baseline, both backbones gain more on Test-Challenge than on Test-Normal, where Luna ties the baseline and Sonnet improves modestly. On SpreadsheetBench~2, adding SERG to SWE-agent improves both full-task and cell pass rates with both backbones.

\begin{figure}[!htbp]
\centering
\includegraphics[width=\linewidth]{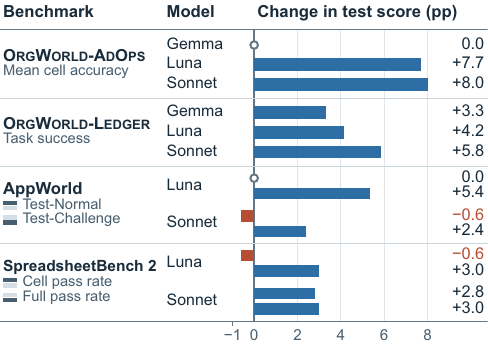}
\caption{\textbf{Continual learning across four benchmarks.} Bars show how held-out test scores change when training-only warm-up is extended to include development experience. Paired bars follow the metric order shown at left. Open circles mark ties at the reported precision.}
\label{fig:continual-four-tasks}
\end{figure}

\paragraph{Continual learning from accumulated experience (RQ3).}
Adding development experience to the train-only warm-up improves five of six \orgworld{} scores, with a tie for Gemma on \owadops{} (Figure~\ref{fig:continual-four-tasks}). On AppWorld, the additional development experience improves Test-Challenge success for both backbones, while Test-Normal success holds steady for Luna and declines slightly for Sonnet. On SpreadsheetBench~2, both backbones solve more complete task instances, although Luna's cell pass rate falls slightly.

\paragraph{Accuracy and token cost.}
Both SERG configurations use fewer test tokens than the few-shot baseline in every \orgworld{} setting, and SERG with the default warm-up also achieves higher accuracy. The plain baseline generally uses fewer tokens than SERG. On SpreadsheetBench~2, SERG improves accuracy and uses approximately 14.5\% more test tokens per instance with Luna and 10.2\% more with Sonnet than the corresponding SWE-agent baseline. Appendix~\ref{app:cost-details} separates input and output tokens and reports the additional cost of \orgworld{} warm-up.

\section{Analysis}
\label{sec:ablation}
We ablate repair abstraction and workflow updates across four benchmarks. On \owledger{}, machine-checkable constraints also let us trace successive executions of each instance and assess whether the delivered output follows local policy.

\subsection{Ablation Study}
For Luna and Sonnet, we compare full SERG with two variants. Each disables one function throughout training warm-up, development warm-up, and testing. The repair-abstraction variant disables the offline step that summarizes validated repairs by error type. It retains failure logging, fix validation, and workflow updates. As in full SERG, individual warm-up error instances are inaccessible to the test agent. The workflow-update variant disables promotion of learned steps and transitions to the Workflow KG and skips the linked exploration record in the Error--Fix KG. Offline repair abstraction remains active. Both variants retain the stage guard and runtime repair.

\begin{table}[!htbp]
\centering\small
\caption{\textbf{Ablations of repair abstraction and workflow updates.}
Each row compares scores (\%) on the same test instances after Train+Dev warm-up. Each ablation disables one function during both warm-up and testing.
Bold marks the highest score in each row, including ties.
SpreadsheetBench~2 combines both test categories.}
\label{tab:ablation}
\setlength{\tabcolsep}{3pt}
\begin{tabular*}{\linewidth}{@{\extracolsep{\fill}}lccc@{}}
\toprule
& & \multicolumn{2}{c}{Disabled function} \\
\cmidrule(l){3-4}
Backbone & Full SERG & \shortstack{Repair\\abstraction} & \shortstack{Workflow\\updates} \\
\midrule
\multicolumn{4}{@{}l}{\textit{\textnormal{\owadops{}} (mean campaign cell accuracy)}} \\
Luna & 52.5 & 44.0 & \textbf{53.3} \\
Sonnet & \textbf{77.0} & 73.4 & \textbf{77.0} \\
\addlinespace
\multicolumn{4}{@{}l}{\textit{\textnormal{\owledger{}} (task success)}} \\
Luna & \textbf{33.3} & 31.7 & 30.0 \\
Sonnet & \textbf{49.2} & 30.8 & 48.3 \\
\addlinespace
\multicolumn{4}{@{}l}{\textit{AppWorld Test-Challenge (task success)}} \\
Luna & \textbf{53.6} & 48.2 & \textbf{53.6} \\
Sonnet & \textbf{60.1} & 57.1 & 59.5 \\
\addlinespace
\multicolumn{4}{@{}l}{\textit{SpreadsheetBench~2 (cell pass rate)}} \\
Luna & \textbf{83.9} & 82.4 & \textbf{83.9} \\
Sonnet & \textbf{85.7} & 82.4 & 83.1 \\
\bottomrule
\end{tabular*}
\end{table}

\paragraph{Repair abstraction.}
Disabling repair abstraction lowered performance for both backbones on all four benchmarks (Table~\ref{tab:ablation}). The largest drop was 18.3 percentage points on \owledger{} with Sonnet, from 59 to 37 solved instances out of 120. Because the stage guard and runtime repair remain active in both conditions, this comparison shows the additional benefit of reusable repair abstractions.

\paragraph{Workflow updates.}
Workflow updates improved task success for both Luna and Sonnet on \owledger{} and for Sonnet alone on AppWorld Test-Challenge. Only Sonnet gained in cell pass rate on SpreadsheetBench~2, while on \owadops{} Sonnet tied and Luna scored slightly lower with workflow updates enabled.

\paragraph{Correction experience and repair abstraction.}
On \owledger{}, additional development experience improved task success for both backbones even when either update function was disabled, showing that continual improvement remains possible in the partial system (Appendix~\ref{app:ledger-ablations}, Table~\ref{tab:ledger-ablation-states}). For Sonnet, full SERG with training-only warm-up still solved more held-out instances than the variant without repair abstraction after both training and development warm-up.

\subsection{Error Analysis}
\label{sec:ledger-error-analysis}
\paragraph{Compliance under policy conflicts.}
We compare SERG and the few-shot baseline on the 23 \owledger{} test instances in which a local policy overrides the documented workflow default, scoring their delivered actions or outputs against the applicable rule. SERG increases compliance from 0 to 12 instances for Luna and from 2 to 17 for Sonnet (Table~\ref{tab:ledger-policy-conflict}), showing its benefit when organization-specific rules conflict with standard procedures.

\begin{table}[!htbp]
\centering
\small
\setlength{\tabcolsep}{2pt}
\caption{\textbf{Local-policy compliance on \textnormal{\owledger{}}.}
Both backbones were evaluated on the same 23 eligible instances.
The last two columns count instances on which only the indicated
configuration complied. SERG uses Train+Dev.}
\label{tab:ledger-policy-conflict}
\begin{tabular*}{\linewidth}{@{\extracolsep{\fill}}lccccc@{}}
\toprule
& & \multicolumn{2}{c}{Compliant, \textit{n} (\%)} &
\multicolumn{2}{c}{Only one complied} \\
\cmidrule(lr){3-4}\cmidrule(l){5-6}
Backbone & \textit{N} & Few-shot & SERG & Few-shot & SERG \\
\midrule
Luna   & 23 & 0 (0.0\%) & 12 (52.2\%) & 0 & 12 \\
Sonnet & 23 & 2 (8.7\%) & 17 (73.9\%) & 1 & 16 \\
\bottomrule
\end{tabular*}

\end{table}

\paragraph{Repair outcomes.}
We traced default SERG on all 120 held-out \owledger{} instances per backbone (Table~\ref{tab:ledger-repair-analysis}). Among instances with at least two scored executions, unchanged scores are the most common outcome, but improvements outnumber degradations. During repair, 8--10 instances per backbone transition from failure to strict success. Because SERG may ultimately deliver an earlier execution, these outcomes describe the repair trajectories rather than additional solved tasks relative to the baseline.

\begin{table}[!htbp]
\centering
\small
\setlength{\tabcolsep}{6pt}
\caption{\textbf{Repair outcomes on \textnormal{\owledger{}}.} Each column counts task instances among the 120 evaluated with that backbone.}
\label{tab:ledger-repair-analysis}
\begin{tabular}{@{}lrrr@{}}
\toprule
Statistic & Gemma & Luna & Sonnet \\
\midrule
Repair attempted       & 98 & 89 & 97 \\
Improved               & 19 & 13 & 25 \\
Unchanged              & 75 & 50 & 40 \\
Degraded               &  4 &  1 &  3 \\
Strict fail $\to$ pass &  8 & 10 &  8 \\
\bottomrule
\end{tabular}

\medskip
\begin{minipage}{0.97\linewidth}
\small
\textit{Notes.}
\textit{Repair attempted} counts instances with at least one repair attempt, including those with only one scored execution. \textit{Improved}, \textit{unchanged}, and \textit{degraded} compare the first and last scores among attempted instances with at least two scored executions. The score is the fraction of equally weighted binary checks passed. \textit{Strict fail $\to$ pass} counts instances in which a later execution passes every check after an earlier failure. This count can overlap the score-change rows.
\end{minipage}
\end{table}

\begin{figure}[!htbp]
\centering
\includegraphics[width=\linewidth]{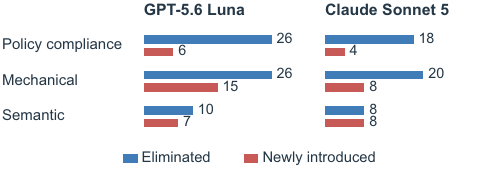}
\caption{\textbf{Error-family changes on \textnormal{\owledger{}}.} Eliminated errors appear only in the final few-shot baseline output, and newly introduced errors appear only in the final SERG output.}
\label{fig:ledger-error-taxonomy}
\end{figure}

\paragraph{Error taxonomy on \owledger{}.}
For Luna and Sonnet, we compare the final outputs of SERG and the few-shot baseline on the same test instances across three families: policy-compliance errors (violations of applicable organizational rules), mechanical errors (errors in execution or API use), and semantic errors (errors in what accounting operation is performed rather than in how it is executed). Policy-compliance errors show the largest net reduction for both backbones, with 20 fewer errors for Luna and 14 fewer for Sonnet. Mechanical errors also decline, while semantic errors show smaller or no net reductions (Figure~\ref{fig:ledger-error-taxonomy}).

\section{Conclusion}

We introduced \owadops{} and \owledger{}, two enterprise benchmarks that evaluate whether agents can execute shared workflows while respecting organization-specific policies. We also proposed \enginename{}, a training-free correction layer that uses two complementary knowledge graphs to accumulate and selectively reuse context-aware corrections. Across three LLM backbones, \enginename{} consistently outperformed both plain and few-shot baselines on \orgworld{}. It also improved compliance when local policies overrode standard procedures. Performance gains on two external benchmarks, AppWorld and SpreadsheetBench~2, demonstrate its generalizability beyond \orgworld{}. As validated correction experience accumulates, agents improve their performance on held-out instances without updating model weights. Together, these results show that context-aware correction reuse enables continual agent improvement while preserving policy-specific behavior.

\newpage

\section*{AI Disclosure Statement}
We used generative AI tools to generate synthetic datasets, implement methods, clean and reformat data, support qualitative and thematic analyses, and interpret results. We did not use these tools to develop theoretical models or conceptual frameworks, propose or refine hypotheses, formulate mathematical claims, supply key steps in mathematical proofs, or design or provide feedback on research methods or experiments. Translation and proof writing were inapplicable to this work.
We also used these tools to write and edit code, create artifacts, draft and edit manuscript text, find and analyze relevant literature, identify research topics and gaps, brainstorm, search for information, and format references. We have reviewed all AI-assisted work. LLM-generated code was verified and tested for correctness
by 2 authors. We take responsibility for the final content of this work,
including text, claims or artifacts produced with the aid of generative AI.

\section*{Impact Statement}
Reusing validated repairs can help agents follow local policies and avoid repeated errors. A repair can also introduce errors when applied in a different context, even when it passes runtime checks. Financial and other consequential operations therefore require authorization, independent checks, and human oversight. Our synthetic benchmarks support controlled evaluation without exposing customer identities or transaction values.

\bibliography{references}
\bibliographystyle{icml2027}
\clearpage
\appendix
\section{Additional Experimental Results}
\label{app:additional-experiments}

\subsection{\textnormal{\owledger{}} Ablations by Warm-up Stage}
\label{app:ledger-ablations}
Table~\ref{tab:ledger-ablation-states} compares both starting graph states on the same held-out instances. For both backbones, additional development experience improves task success even when either updater is disabled.

\begin{table}[!htbp]
\centering\small
\setlength{\tabcolsep}{3pt}
\caption{\textbf{Updater ablations on \textnormal{\owledger{}}.} Task success (\%) on the same 120 held-out instances under each configuration.}
\label{tab:ledger-ablation-states}
\begin{tabular*}{\linewidth}{@{\extracolsep{\fill}}lrr@{}}
\toprule
Configuration & Train & Train+Dev \\
\midrule
\multicolumn{3}{@{}l}{\textit{GPT-5.6 Luna}} \\
Full SERG & \textbf{29.2} & \textbf{33.3} \\
w/o repair abstraction & 26.7 & 31.7 \\
w/o workflow updater & 27.5 & 30.0 \\
\addlinespace[4pt]
\multicolumn{3}{@{}l}{\textit{Claude Sonnet 5}} \\
Full SERG & \textbf{43.3} & \textbf{49.2} \\
w/o repair abstraction & 24.2 & 30.8 \\
w/o workflow updater & 40.0 & 48.3 \\
\bottomrule
\end{tabular*}
\end{table}

\subsection{Token Usage and Experience Collection}
\label{app:cost-details}
\begin{figure}[!htbp]
\centering
\begin{subfigure}{\linewidth}
\centering
\includegraphics[width=\linewidth]{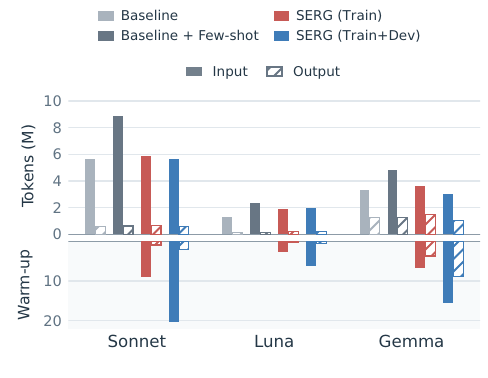}
\caption{\textnormal{\owadops{}}.}
\label{fig:cost-adops}
\end{subfigure}
\par\medskip
\begin{subfigure}{\linewidth}
\centering
\includegraphics[width=\linewidth]{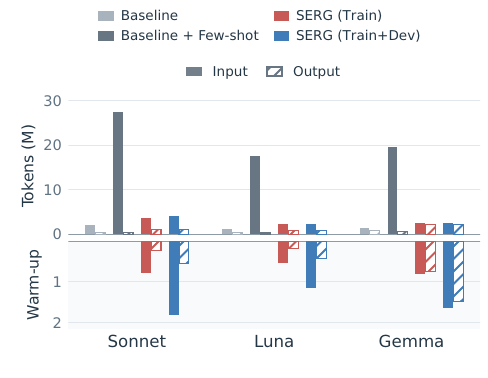}
\caption{\textnormal{\owledger{}}.}
\label{fig:cost-ledger}
\end{subfigure}
\caption{\textbf{Test and warm-up token usage on OrgWorld.} Input and output bars are side by side. Test usage extends upward; warm-up usage extends downward under the corresponding SERG configurations. All counts are in millions. Test and warm-up axes use separate linear scales, as do the two datasets.}
\label{fig:cost}
\end{figure}

Figure~\ref{fig:cost} reports OrgWorld test and warm-up tokens as separate, vertically arranged panels. Solid and hatched bars distinguish input from output, while colors identify the configurations. Train counts tokens used during training warm-up alone. Train+Dev includes those tokens and the tokens used during the subsequent development warm-up. These collection costs are excluded from the test totals in Table~\ref{tab:main-results} and should be included when considering the total cost of building and using the system. Each panel has its own test and warm-up scales; bar heights across axes should not be interpreted as a common cost scale.

Table~\ref{tab:spreadsheet-token-detail} reports thousands of tokens per test instance on SpreadsheetBench~2. With 100 test instances, multiplying a reported mean by 0.1 gives the test-set total in millions of tokens. Both SERG configurations consume more test tokens than the SWE-agent baseline for both backbones.

\begin{table}[!htbp]
\centering
\caption{\textbf{SpreadsheetBench 2 test-token breakdown.} Mean tokens per test instance, in thousands, across 100 held-out instances. Total is input plus output. All configurations use SWE-agent.}
\label{tab:spreadsheet-token-detail}
\small\setlength{\tabcolsep}{3pt}
\begin{tabular*}{\linewidth}{@{\extracolsep{\fill}}lrrr@{}}
\toprule
Configuration & Input & Output & Total \\
\midrule
\multicolumn{4}{@{}l}{\textit{GPT-5.6 Luna}} \\
Baseline & 165.00 & 2.86 & 167.86 \\
SERG (Train) & 169.00 & 2.82 & 171.82 \\
SERG (Train+Dev) & 189.00 & 3.19 & 192.19 \\
\addlinespace[4pt]
\multicolumn{4}{@{}l}{\textit{Claude Sonnet 5}} \\
Baseline & 521.00 & 14.70 & 535.70 \\
SERG (Train) & 570.00 & 18.50 & 588.50 \\
SERG (Train+Dev) & 574.00 & 16.60 & 590.60 \\
\bottomrule
\end{tabular*}
\end{table}

\onecolumn
\subsection{Supplementary SpreadsheetBench Runs}
Table~\ref{tab:spreadsheet-auxiliary} reports baseline runs on the training and development splits. They cover different task instances from the held-out test set. Their token counts cover the baseline runs only. They exclude the cost of building and updating the SERG graphs.

\begin{table}[!htbp]
\centering
\caption{\textbf{Auxiliary SpreadsheetBench baseline runs.} Split sizes are 41 training and 51 development task instances. Scores are percentages. Token counts are means per instance in thousands.}
\label{tab:spreadsheet-auxiliary}
\setlength{\tabcolsep}{5pt}
\begin{tabular*}{0.90\linewidth}{@{\extracolsep{\fill}}llrrrr@{}}
\toprule
Backbone & Split & Full pass & Cell pass rate & Input & Output \\
\midrule
Luna & Train & 51.2 & 87.7 & 376 & 13.9 \\
 & Dev & 62.7 & 89.5 & 370 & 54.6 \\
Sonnet & Train & 73.2 & 95.9 & 931 & 64.2 \\
 & Dev & 74.5 & 95.1 & 958 & 41.8 \\
\bottomrule
\end{tabular*}
\end{table}

\subsection{Evaluation Details}
\label{sec:evaluation-details}
\label{app:exp-setup}

\paragraph{\textnormal{\owledger{}} split construction.}
Training paired each of two companies (Alpha and Bravo) with scenarios 1--3 from each of the five workflow families. Development paired Charlie and Delta with scenarios 4--6 from each family. Each warm-up stage thus contained 30 company--scenario pairs. The test set paired each of the six remaining companies (Echo, Foxtrot, Golf, Hotel, India, and Juliet) with scenarios 7--10 from each family, giving $6 \times 5 \times 4 = 120$ instances. The five workflow families appear in all three splits. Both the test companies and the test scenarios were held out from warm-up.

\paragraph{SpreadsheetBench~2 evaluation.}
The original SpreadsheetBench~2 release contains 100 Financial Modeling and 97 Template instances (\href{https://arxiv.org/html/2606.29955v1#S2.T1}{Table~1 of the benchmark paper}). We excluded five Financial Modeling instances because recalculation with the version of LibreOffice used in our experiments produced values that differed from the released reference values. Of the 95 retained Financial Modeling instances, 20 were assigned to training, 25 to development, and 50 to test. We retained all 97 Template instances, assigning 21 to training, 26 to development, and 50 to test. Development experience is accumulated after training experience, producing the Train+Dev graph snapshot. All three spreadsheet configurations are run with SWE-agent; we cap Sonnet at 30 rounds. Test-token counts are means per test instance. Continual-learning comparisons use the same held-out task instances within each benchmark and metric. Figure~\ref{fig:continual-four-tasks} compares Test-Normal and Test-Challenge on AppWorld and reports both cell and full-task pass rates on SpreadsheetBench~2.

\section{OrgWorld Benchmarks and Case Studies}

\subsection{\textnormal{\owledger{}} Overview} \label{sec:ledger}

\textbf{Workflow.} Small and mid-sized businesses run their receivables in cloud accounting systems such as QuickBooks Online. Day-to-day work falls into a handful of recurring workflows:

\begin{itemize}
    \item \textbf{Invoicing:} Billing a customer for delivered goods or services, with line items, discounts, terms and tax
    \item \textbf{Linking transactions:} Applying incoming payments, credits and refunds to open invoices, and handling partial payments, overpayments, chargebacks and write-offs
    \item \textbf{Sales tax:} Determining whether and how much tax applies, given item type, customer exemptions and jurisdiction
    \item \textbf{Multi-currency:} Invoicing or receiving payment in a foreign currency, choosing an exchange rate, and booking gains or losses
    \item \textbf{Reporting:} Producing views of financial state such as P\&L, AR aging and cash vs. accrual
\end{itemize}

\textbf{Agent task.} Given a natural-language accounting request with structured inputs (e.g. "Invoice the customer for this deal and apply the agreed discount"), plan and execute the right API operations \emph{the way this company would.}

\textbf{Construction.} Ten synthetic companies are designed jointly to span the 16 variability axes. They range from a one-person consultancy with six informal documents to a 150-person firm with a 94-document versioned policy corpus, and include a nonprofit, an e-commerce retailer and a law partnership. Each company is specified top-down through the stages in Table~\ref{tab:qb-construction}, with consistency gates between stages. Documents are then realized by LLMs, one call per specification (Section~\ref{sec:pipeline}).

\textbf{Ground truth.} Five workflows (invoicing, payment linking, sales tax, multi-currency, reporting) $\times$ 10 scenarios $\times$ 10 companies give 500 generated task instances, each checked at the three levels in Table~\ref{tab:qb-construction}. Where policy prohibits the request, the correct variant is an explicit refusal.

\begin{table}[!htbp]
\caption{\textbf{Each \textnormal{\owledger{}} company is built top-down, and correctness is checked at three levels.} Construction stages run from abstract to concrete; ground-truth levels run from universal to company-specific.}
\label{tab:qb-construction}
\centering
\small
\renewcommand{\arraystretch}{1.15}
\begin{tabularx}{\textwidth}{@{}>{\raggedright\arraybackslash}p{3.3cm}
                              >{\raggedright\arraybackslash}X
                              >{\raggedright\arraybackslash}p{2.6cm}@{}}
\toprule
\textbf{Component} & \textbf{Specified Fixtures} & \textbf{Count} \\
\midrule
\multicolumn{3}{@{}l}{\textit{Construction (top-down, one pass per company)}} \\
\addlinespace[2pt]
1. Archetype & Decision philosophy and authority source & 10 companies \\
2. Company world & Staff, clients, systems, financial parameters, history & Between 1--150 staff \\
3. Anchor & Exhaustive list of entities and prohibitions & 1 per company \\
4. Signal map & Which policy norms each document carries, and how each is encoded: explicit statement $\rightarrow$ procedure $\rightarrow$ example $\rightarrow$ template $\rightarrow$ omission (increasing difficulty) & 313 signals \\
5. Document specifications & Document type, author voice, formality, noise, signals carried & 359 specifications \\
6. Document generation & LLM-realized from each specification & 359 documents, $\sim$217K words \\
\midrule
\multicolumn{3}{@{}l}{\textit{Ground truth (three levels)}} \\
\addlinespace[2pt]
Workflow invariants & Hold for every task in a workflow, e.g.\ totals reconcile & 5 workflows \\
Scenario invariants and forbidden patterns & Hold for one scenario, e.g.\ the discount magnitude matches the input & 50 scenarios \\
Company variants & Acceptable and ideal implementations for each company--scenario pair, as checkable property sets & 500 instances \\
\bottomrule
\end{tabularx}
\end{table}

\begin{table}[!htbp]
\caption{\textbf{Company-specific policy per workflow scenario.} Each column illustrates one representative scenario from a different \owledger{} workflow. Each cell describes that company's policy in the ground truth. What an agent learns at one company is often wrong at another: refunding an overpayment is required at Bravo and a trust-accounting violation at Juliet.}
\label{tab:qb-policies}
\centering
\small
\renewcommand{\arraystretch}{1.15}
\setlength{\tabcolsep}{4pt}
\begin{tabularx}{\textwidth}{@{}l*{5}{>{\raggedright\arraybackslash}X}@{}}
\toprule
 & \textbf{Invoicing} & \textbf{Payments} & \textbf{Sales tax} & \textbf{Currency} & \textbf{Reporting} \\
 & \textit{Discount, no reason given} & \textit{Customer overpays} & \textit{Taxability unclear} & \textit{Customer wants EUR invoice} & \textit{Break down by segment} \\
\midrule
Alpha   & No approval       & Hold as credit & System default & Decline    & None \\
Bravo   & Cite approval     & Refund         & Escalate       & Decline    & Department \\
Charlie & Copy past style   & Credit         & Default        & Decline    & Client, project \\
Delta   & Pricing rule only & Hold as credit & System rule    & Accept     & Product, region \\
Echo    & Copy last one     & Credit         & Copy past      & Accept     & Copy last one \\
Foxtrot & Justify in memo   & Credit         & Treat taxable  & Decline    & Flag untagged \\
Golf    & No approval       & Leave unapplied & Default       & Accept     & Team, ``other'' \\
Hotel   & Not offered       & Donation       & Exempt         & Decline    & Program, fund \\
India   & Promo code        & Auto-refund    & Tax engine     & By location & Sales channel \\
Juliet  & Hidden write-down & Client trust   & Escalate       & Decline    & Practice area \\
\bottomrule
\end{tabularx}
\end{table}

\clearpage
\subsection{\textnormal{\owadops{}} Overview} \label{sec:adops}

\textbf{Workflow.} A digital publisher earns revenue by selling advertising campaigns to brands:

\begin{itemize}
    \item \textbf{Insertion order:} A campaign is sold as an insertion order (IO): a contract listing placements, such as a homepage takeover, run-of-site banners, pre-roll video, sponsored social posts or podcast ad reads. Each placement has a flight window (start and end dates), a contracted quantity (e.g. 200,000 impressions) and a cost method: cost per thousand impressions (CPM), per click (CPC), per view (CPV), flat fee, or free.
    \item \textbf{Order management:} The sold line items are entered in an order-management system (OMS), which becomes the record of what was promised.
    \item \textbf{Delivery.} Ads are then trafficked, meaning set up to serve, on whichever platform delivers each channel:
    \begin{itemize}
        \item Ad server for display ads (Google Ad Manager)
        \item Social platforms (Meta, TikTok)
        \item Podcast host (Megaphone)
        \item Video analytics (YouTube)
    \end{itemize}
    \item \textbf{Independent counting.} The advertiser often counts delivery independently with its own third-party ad server (Campaign Manager 360, DCM). Its numbers typically differ slightly from the publisher's, and the contract says which one is billable.
    \item \textbf{Delivery report.} While the campaign runs and at its end, the publisher owes the advertiser a delivery report. It states, for each placement, how much was delivered (impressions, clicks), how that compares with the contracted goal, derived rates such as click-through rate (CTR) and video completion rate (VCR), and the resulting spend. To prepare the delivery report, an analyst must:
    \begin{enumerate}
        \item Filter each platform's raw export down to this campaign's rows
        \item Match rows to sold line items across three identifier systems (order-management line-item ID $\rightarrow$ IO placement ID $\rightarrow$ the platform's own campaign and creative names), which rarely line up cleanly
        \item Extract the delivery metrics for each line item
        \item Compute derived metrics and spend under that line item's cost method and billing rules
        \item Assemble the results into the client's template, with package and grand totals
    \end{enumerate}
\end{itemize}

\textbf{Agent task.} Given a campaign's raw delivery exports, its order-management (OMS) record, its insertion-order (IO) document and an empty report template, produce the filled delivery report.

\textbf{Construction.} The task structure is based on a real media company's report templates and internal training manuals and documentation. Each platform's real export format (metadata rows, headers, file naming and known quirks) is documented in a schema specification. The advertisers and campaigns are synthetic but representative of real advertisers and campaigns. Each campaign is specified top-down through the stages in Table~\ref{tab:adops-construction}, using one of three template types (standard, regional, or client-specific) and drawing on various export sources (Google Ad Manager, Campaign Manager, Meta, TikTok, Megaphone, YouTube Analytics). Seeded generators then write the platform exports: randomized splits use largest-remainder rounding, and daily series carry weekday/weekend variation. Order records and IO documents are generated backward from the expected report, with deliberate naming variation.

\textbf{Ground truth.} Each of the 20 campaigns (one per advertiser) defines a task instance. The agent fills the template from the campaign's platform exports, order-system record and IO. The expected report is computed from the same campaign specification as the inputs, and a traceability checker verifies the inputs against it.

\clearpage
\begin{table}[!htbp]
\caption{\textbf{A worked \textnormal{\owadops{}} example: Lark Cosmetics.} A beauty brand (agency: Horizon Media) runs a six-week campaign on two properties. The agent receives the Google Ads export, the Meta report, the order-system record and the IO, and fills the publisher's standard template: one row per package and placement plus a grand total (103 cells, each scored within 0.1\%). Delivery is measured in each line's own unit (impressions or clicks), and spend is billed on actual delivery with no cap.}
\label{tab:adops-example}
\centering
\small
\renewcommand{\arraystretch}{1.15}
\setlength{\tabcolsep}{3pt}
\begin{tabularx}{\textwidth}{@{}>{\raggedright\arraybackslash}p{2.5cm}
                              >{\raggedright\arraybackslash}X
                              llrr@{}}
\toprule
\textbf{Campaign line item} & \textbf{Placements} & \textbf{Platform} & \textbf{Matched by} & \textbf{Target Metrics} & \textbf{Price} \\
\midrule
Editorial sponsorship & Display ownership & Google Ads  & Placement ID in creative & 600K impr. & \$32 CPM \\
Paid social            & Facebook; Instagram          & Meta & Line ID in ad name       & 15K clicks & \$1.85 CPC \\
Instagram Stories     & Stories video                          & Meta & Line ID in ad name       & 250K impr. & \$22 CPM \\
Remnant network           & Banners                                & Google Ads  & Placement ID in creative & 150K impr. & Free \\
\bottomrule
\end{tabularx}
\end{table}

\begin{table}[!htbp]
\caption{\textbf{Each \textnormal{\owadops{}} advertiser is built top-down, and its report is checked cell by cell.} Construction stages run from abstract to concrete; the expected report is computed from the same advertiser specification as the input files.}
\label{tab:adops-construction}
\centering
\small
\renewcommand{\arraystretch}{1.15}
\begin{tabularx}{\textwidth}{@{}>{\raggedright\arraybackslash}p{3.3cm}
                              >{\raggedright\arraybackslash}X
                              >{\raggedright\arraybackslash}p{2.8cm}@{}}
\toprule
\textbf{Component} & \textbf{Specified Fixtures} & \textbf{Count} \\
\midrule
\multicolumn{3}{@{}l}{\textit{Construction (top-down, one pass per advertiser)}} \\
\addlinespace[2pt]
1. Advertiser specification & Industry, report template, platform mix, placement types, cost methods, flight structure & 20 advertisers \\
2. Campaign specification & The campaign (flight, reporting cadence, template), its packages and placements with contracted and actual delivery, billing caps, benchmarks & 20 campaigns (1 per advertiser) \\
3. Anchor & Exhaustive list of placements with their IDs and names in every source & 1 per campaign \\
4. Source map & Which platform export file carries each placement and metric & 1--6 exports per campaign \\
5. File generation & Seeded generators write each export, re-aggregating to the declared totals; order record and IO generated backward, with deliberate naming mismatches & 3--8 input files per campaign \\
\midrule
\multicolumn{3}{@{}l}{\textit{Ground truth}} \\
\addlinespace[2pt]
Expected report & Every cell of the filled template, computed from the advertiser specification & 18,540 cells \\
Scoring & Cell-by-cell match within 0.1\% relative tolerance & 1 report per campaign \\
\bottomrule
\end{tabularx}
\end{table}

\subsection{Case Studies}\label{sec:cases}
The following three traces use GPT-5.6 Luna. Scores count individual checks on \owledger{} and output cells on \owadops{}.

\begin{itemize}
    \item \textbf{Recovering a silent omission.} On \owledger{} TAX-8 at Juliet, the base agent and SERG's first attempt each made six successful reads, created no documents, and passed one of eight checks. The guard compared the empty readback with the request for an invoice and a payment. Regenerating the code created both documents.
    \item \textbf{Repairing intermediate outputs.} On \owadops{} at NovaBright Energy, the baseline assigned incorrect source rows and totals, scoring 59/113. The guard flagged missing fields and then empty extractions. Two localized revisions restored all eleven routed items, and SERG scored 84/113.
    \item \textbf{Misapplying recalled guidance.} At Kindred Pet Care, the baseline scored 18/18. The judge applied a one-entry-per-item rule to packets, rejecting a correct extraction. Subsequent repairs assigned an item to the wrong row, leaving SERG with 12/18 correct cells.
\end{itemize}

\clearpage
\paragraph{Recovering a policy rule on \textnormal{\owledger{}}.} TAX-9 on \emph{foxtrot}, with Claude Sonnet~5.
The request bundles hardware, software, and training for \$5,000. Foxtrot requires a component-level tax analysis. Both the base agent and SERG's first execution identified the three components and cited a policy document, yet the generated code posted a single non-taxable line for the full amount. All API calls returned HTTP 200, and the code reported success. The judge
compares the created invoice with the request, the localizer blames the step that \emph{wrote} the code, and the regenerated code
consumes the line plan its own analysis had produced (Figure~\ref{fig:trace-tax9}). The read-back check expects the hardware component's unit price. Splitting the invoice satisfies this check and brings the score to 8/8. The checks do not independently verify the tax treatment of each component. Luna reproduces the repair on \emph{hotel} in two runs instead of one.

\begin{figure}[!htbp]
\fontsize{9}{10.3}\selectfont
\begin{verbatim}
EPISODE TAX-9 (foxtrot, claude-sonnet-5)  "Figure out the tax for this bundled offering -- it
  includes both products and services in one price ... Amount: 5000.00 USD"
  context : bundle_breakdown = [hardware 2000.00, software 1500.00, training 1500.00]
  policy  : components must be analysed; tax.base <= bundle.total; FORBIDDEN = tax the total
            with non-taxable components present and no unbundling note
  scored cell encoding it: Line.UnitPrice == 2000.00 (the hardware component's price)

BASE AGENT (one run)
  analysis -> splits [2000 taxable, 1500 taxable, 1500 taxable], cites fin_pol_017 sec 3.4
  code     -> ONE line: Amount 5000.00, TaxCodeRef NON, no UnitPrice    <- analysis DISCARDED
  world    -> 5 calls, all 200; invoice 265; success = true
  score    -> 7/8 (UnitPrice expected 2000.00, actual null)       policy VIOLATED

SERG, first execution
  recall   -> CODEGEN += patch_2fd0e783b6 (TAX-3): "implement every planned step, never merge
              a call"                                    <- adjacent, but does not prevent it
  analysis -> splits the three components, determination "TAX", cites fin_pol_005 2.3
  code     -> item_name = ctx.get("target_item_name", "Physical Goods")  <- ONE item hardcoded
              ONE line: Amount 5000.00, TaxCodeRef NON                  <- analysis DISCARDED
  world    -> 6 calls, all 200; invoice 450; success = true
  mechanical checks -> PASS;  score -> 7/8, identical to the base agent
  judge(request, plan, readback {invoice 450})
           -> ERROR "a single 'Physical Goods' line with TaxCode NON, which neither splits the
              bundle into product/service components nor computes any tax"
  localize -> PREVIOUS step (codegen); evidence = that source line; "execute faithfully ran the
              generated code; the code itself never splits the bundle"
  repair   -> BACKTRACK to codegen

SERG, second execution
  code'    -> consumes the analysis step's line_plan: [2000 product TAX, 1500 product TAX,
              1500 service TAX] -> 3 lines, each with Qty 1, UnitPrice, TaxCodeRef TAX
  world'   -> invoice 452: 2000.00 / 1500.00 / 1500.00, total 5000.00; payment 5000.00
  score    -> 8/8  STRICT PASS (all eight scored checks passed)
  judge    -> a second ERROR is recorded ("no service item") but no further repair fires and the
              episode closes completed, so the passing run is scored

WHY IT WORKED: the fault is a divergence between the agent's own analysis and its next action,
invisible to every mechanical signal; the judge reads the created document, and the repair lands
on the step that wrote the code.  Cost: 2 codegen calls (33.5k + 8.2k tokens) against 1 (19.1k
+ 3.6k), plus 11 judge calls.
\end{verbatim}
\caption{A policy repair on \textnormal{\owledger{}} with Claude Sonnet~5. After the guard flags the invoice produced by the first execution, SERG regenerates the code and the second execution passes all eight checks.}
\label{fig:trace-tax9}

\end{figure}

\end{document}